\documentclass[10pt,twocolumn,letterpaper]{article}

\usepackage[pagenumbers]{cvpr} 

\newcommand{\ready}[1]{{\color{black}#1}}

\usepackage{multirow}
\usepackage{colortbl}
\usepackage{pifont}
\definecolor{groupbg}{HTML}{E9EDF2}
\newcommand{\best}[1]{\textbf{#1}}
\newcommand{\second}[1]{\underline{#1}}
\newcommand{\cmark}{\ding{51}}
\newcommand{\xmark}{\ding{55}}

\definecolor{cvprblue}{rgb}{0.21,0.49,0.74}
\usepackage[pagebackref,breaklinks,colorlinks,allcolors=cvprblue]{hyperref}

\def\confName{CVPR}
\def\confYear{2027}

\title{
A Simple World Action Model
}

\author{
\normalsize
Haodong Li$^\ast$\quad
Shaoteng Liu$^\dagger$\quad
Wei Huang\quad
Tianyu Wang\quad
Chongjian Ge\quad
Shuai Yang\quad
Chenzhi Liu\quad
Zanyi Wang\quad
\\\normalsize
Xi Chen\quad
Xiaojuan Qi\quad
Yukang Chen\quad
Zhe Lin\quad
Manmohan Chandraker\\\normalsize
UCSD\quad
Adobe
}

\begin{document}
\twocolumn[{%
  \maketitle
  \begin{minipage}{\textwidth}
  \captionsetup{type=figure}
  \centering
  \includegraphics[width=\linewidth]{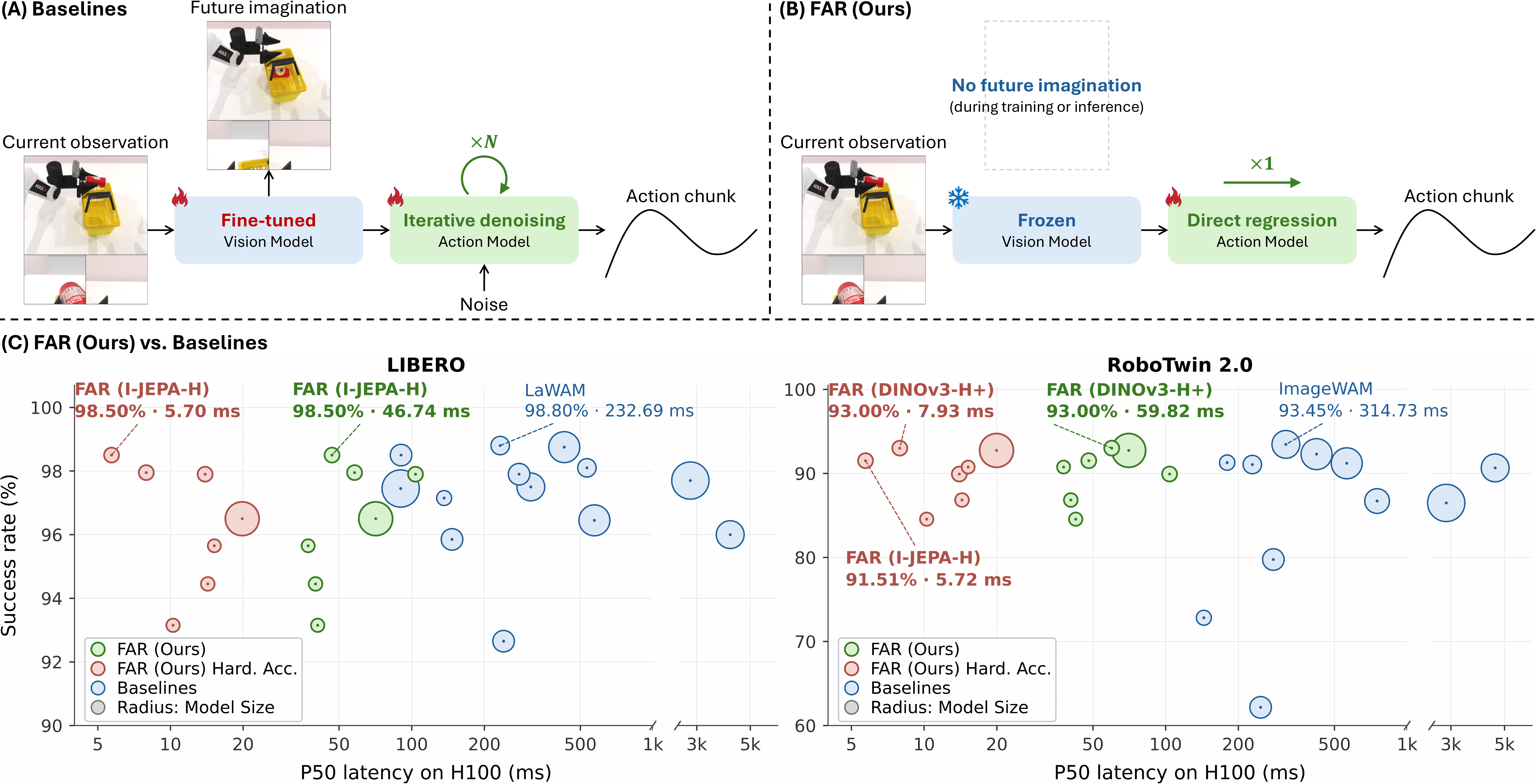}
  \vspace{-.6cm}
  \caption{
    \textbf{What does a strong WAM need for next-action-chunk prediction on tasks seen during training? Good pretrained visual features suffice.}
    \textbf{(A)} WAMs built on pretrained vision models often use downstream fine-tuning, future imagination, and iterative action denoising.
    \textbf{(B)} FAR learns actions directly from frozen visual features using only an $L_1$ loss.
    It predicts an action chunk in one forward pass, without future imagination.
    \textbf{(C)} On LIBERO~\cite{liu2023libero} and RoboTwin~2.0~\cite{chen2025robotwin}, FAR (green) rivals leading baselines (blue) at lower eager end-to-end (E2E) latency, showing that good pretrained visual features suffice for strong robot policies.
    Hardware acceleration further brings FAR's fastest configurations (red) below 6~ms on H100, with task conditions precomputed and I/O excluded.
    }
  \label{fig:teaser}
\end{minipage}
\par
  \vspace{.6cm} 
}]
\ready{

\begingroup
\renewcommand{\thefootnote}{\ensuremath{\dagger}}
\footnotetext{Project lead.}
\renewcommand{\thefootnote}{\ensuremath{\ast}}
\footnotetext{Work done during HL's internship at Adobe.}
\endgroup

\begin{abstract}
World action models (WAMs) use visual world modeling to guide action prediction from current observations.
In the setting of next-action-chunk prediction on tasks seen during training, existing WAMs often use downstream visual fine-tuning, future imagination, and iterative action denoising to turn pretrained vision models into robot policies.
But are these mechanisms necessary?
We show that good pretrained visual features suffice.
We introduce \textbf{FAR} (feature-to-action regression), a simple and fast WAM\footnote{
\ready{
We use ``WAM'' broadly to include vision action models such as FAR and NowWAM~\cite{wang2026nowwam} that do not explicitly predict future observations.
}
} recipe that regresses actions directly from frozen visual features using only an $L_1$ loss.
It generates action chunks in one forward pass without future imagination and keeps the vision backbones fixed during training.
We implement FAR with seven pretrained visual encoders and evaluate it on LIBERO, RoboTwin~2.0, and real-world conveyor grasping tasks.
Our best configurations achieve 98.50\% success on LIBERO and 93.00\% on RoboTwin~2.0, comparable to leading WAMs.
On real-world conveyor grasping tasks, FAR achieves 60\% success at 6.0~cm/s, compared with 0\% for FastWAM and $\pi_{0.5}$.
Thanks to FAR's algorithmic simplicity and hardware acceleration, our fastest configurations achieve median H100 latencies of 5.70~ms on LIBERO and 5.72~ms on RoboTwin~2.0 (I/O excluded).
To our knowledge, in this setting, FAR is one of the simplest and fastest (when hardware accelerated) WAM recipes to date$^{\text{\ref{fn:to_date}}}$, with highly competitive performance.
Project page: \texttt{\url{https://haodong2000.github.io/FAR}}.
\end{abstract}

\section{Introduction}
\label{sec:intro}

We humans are always interacting with the physical world using our ``policy models''.
In general, we need reasoning when planning what to do over a long horizon (e.g., deciding which experiments to run before the paper deadline).
But in familiar situations, we usually don't reason about what to do in the next moment (e.g., reaching for a coffee mug while waiting for the AI agent).
Also, we need reasoning when facing unfamiliar tasks (e.g., making a latte for the first time), while making our usual morning latte can proceed directly from experience, without explicit reasoning.

World action models (WAMs) use visual world modeling to guide the prediction of the next action chunk from current observations.
Existing WAMs often use downstream fine-tuning to adapt pretrained visual features to the robotics domain, future imagination to predict possible outcomes, and iterative action denoising to model action distributions~\cite{bi2025motusunifiedlatentaction,kim2026cosmos,lingbot-va2026} (Fig.~\ref{fig:teaser} A).
But do WAMs really need these mechanisms for next-action-chunk prediction on familiar tasks?
We show that in this setting, good pretrained visual features suffice to learn strong robot policies through direct action regression, without any of these mechanisms.

We propose \textbf{FAR} (feature-to-action regression), a simple and fast WAM recipe (Fig.~\ref{fig:teaser} B).
Given current RGB observations and a task ID, FAR regresses the next action chunk in one forward pass from multi-layer features of a frozen visual encoder.
We train only the action model using only an $L_1$ loss on demonstrated actions.
FAR predicts no future images or latents during policy training or inference.
At deployment, the robot executes a prefix of each chunk and replans from new observations.

We instantiate FAR with seven frozen visual encoders pretrained for general visual tasks and evaluate these FAR variants on LIBERO~\cite{liu2023libero} and RoboTwin~2.0~\cite{chen2025robotwin}.
These encoders come from the JEPA family (I-JEPA-H~\cite{assran2023ijepa} and V-JEPA2-H~\cite{assran2025vjepa2}), the DINO family (DINOv3-H+ and DINOv3-7B~\cite{simeoni2025dinov3}),
Wan2.2 I2V~\cite{wan2025wan}, MiniMaxH3 FL2VA~\cite{minimax2026h3}, and FLUX.2 Klein~\cite{blackforestlabs2026flux2klein}.
FAR's best configurations achieve 98.50\% success on LIBERO and 93.00\% on RoboTwin~2.0, comparable to leading WAMs (Tabs.~\ref{tab:libero},~\ref{tab:robotwin}).
We further evaluate FAR on a dynamic real-world benchmark where a Unitree G1 grasps a moving cup from a conveyor (Fig.~\ref{fig:qc_real}).
FAR (I-JEPA-H) achieves 60\% success at 6.0~cm/s, while both FastWAM and $\pi_{0.5}$ fail in all 20 trials (Tab.~\ref{tab:realworld}).

FAR's direct feature-to-action regression also yields low inference latency.
Under the same native eager end-to-end (E2E) timing protocol, its configurations with the best success rates are about $5\times$ faster than LaWAM~\cite{chen2026lawam} on LIBERO and \mbox{ImageWAM}~\cite{zhang2026imagewam} on RoboTwin~2.0 (Fig.~\ref{fig:teaser}~C).
We further reduce inference latency with CUDA Graphs, selective compilation, and task condition precomputation, while retaining native precision and keeping full action chunks bitwise identical to native eager outputs.
FAR's fastest configurations, both using \mbox{I-JEPA-H}, reach median latencies of 5.70~ms~on~LIBERO and 5.72~ms~on~RoboTwin~2.0 with external I/O excluded.
These latencies are lower than those of RealtimeWAM~\cite{lv2026realtimewam} under the same timing protocol (Tabs.~\ref{tab:libero_efficiency},~\ref{tab:robotwin_efficiency}).
All latencies are measured on a single H100 GPU at batch size~1.
Our summarized contributions are:

\begin{table}[t]
  \caption{
  \textbf{Conceptual comparison of WAMs.}
    The columns indicate the following: frozen vision backbones during policy training; no future image or latent prediction during policy training or inference; and direct regression of action chunks in one forward pass.
    }
  \label{tab:conceptual}
  \vspace{-.2cm}
  \centering
  \small
  \setlength{\tabcolsep}{3pt}
  \renewcommand{\arraystretch}{1.10}
  \begin{tabular*}{\columnwidth}{@{\extracolsep{\fill}}lccc@{}}
    \toprule
    Method & \shortstack{Frozen\\vision}
      & \shortstack{No future\\imagination}
      & \shortstack{Direct action\\regression} \\
    \midrule
    Motus~\cite{bi2025motusunifiedlatentaction} & \xmark & \xmark & \xmark \\
    Cosmos Policy~\cite{kim2026cosmos} & \xmark & \xmark & \xmark \\
    LingBot-VA~\cite{lingbot-va2026} & \xmark & \xmark & \xmark \\
    FastWAM~\cite{yuan2026fastwam} & \xmark & \xmark & \xmark \\
    LaWAM~\cite{chen2026lawam} & \xmark & \xmark & \xmark \\
    ImageWAM~\cite{zhang2026imagewam} & \xmark & \xmark & \xmark \\
    FasterWAM~\cite{zhao2026faster} & \xmark & \xmark & \xmark \\
    LeWAM~\cite{fang2026lewam} & \cmark & \xmark & \xmark \\
    NowWAM~\cite{wang2026nowwam} & \xmark & \cmark & \cmark \\
    \midrule
    \textbf{FAR (Ours)} & \cmark & \cmark & \cmark \\
    \bottomrule
  \end{tabular*}
  \vspace{-.200cm}
\end{table}

\begin{itemize}
    \item We ask what a strong WAM actually needs for next-action-chunk prediction on seen tasks and introduce \textbf{FAR},
    a recipe that regresses action chunks directly from frozen visual features.
    To our knowledge, in this setting, FAR is one of the simplest and fastest (when hardware accelerated) WAM recipes to date\footnote{
    October 2026.
    \label{fn:to_date}
    }, with highly competitive performance.
    \item We show that good pretrained visual features are sufficient to learn strong robot policies in this setting.
    On LIBERO and RoboTwin~2.0, FAR delivers success rates comparable to leading WAMs at substantially lower inference latency, especially when hardware accelerated.
    Real-world conveyor grasping further demonstrates FAR's effectiveness in dynamic manipulation, with substantially higher success rates than FastWAM and $\pi_{0.5}$.
\end{itemize}

\begin{figure*}[t]
  \centering
  \includegraphics[width=\textwidth]{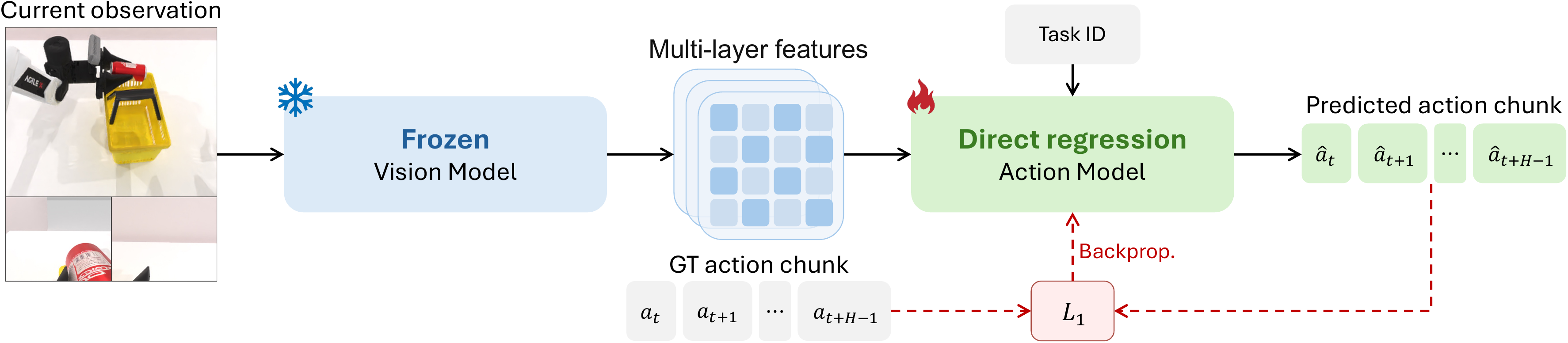}
  \vspace{-.6cm}
  \caption{
  \textbf{Overview of FAR.}
  FAR combines a frozen pretrained vision model with an action model trained from scratch.
  The vision model extracts multi-layer features from the current observation.
  The action model's main component is an action transformer,
  which performs self-attention~\cite{vaswani2017attention} with Q/K/V from concatenated fused visual and blank action tokens.
  The task-ID embedding conditions each block via AdaLN~\cite{perez2018film,peebles2023scalable}.
  Training minimizes only an $L_1$ loss between predicted and demonstrated actions.
  }
  \label{fig:pipeline}
  \vspace{-.2cm}
\end{figure*}

\section{Related Work}
\label{sec:related_work}

\subsection{General world action models}
\label{sec:rw:conventional}

World action models use visual world modeling to guide the prediction of the next action chunk from current observations.
Many existing WAMs~\cite{bi2025motusunifiedlatentaction,kim2026cosmos,lingbot-va2026} follow a common recipe for transferring pretrained visual priors to robot policies.
Downstream fine-tuning adapts pretrained generalist visual features to the robotics domain;
future imagination exploits generative visual priors to predict possible outcomes;
and iterative action denoising models distributions over multiple valid action sequences.

Some methods condition diffusion policies on generated future images or predictive video features~\cite{black2024susie,hu2025vpp,huang2025enerverse,lingbot-va2026,ye2026world,kim2026cosmos}.
Others jointly model future observations and actions~\cite{zhu2025uwm,shen2026videovla,bi2025motusunifiedlatentaction}.
These methods have achieved strong performance, but in the setting of next-action-chunk prediction on seen tasks, are these mechanisms necessary for a strong WAM?

\subsection{Simplifying WAM recipes}

Several recent WAMs explore simpler designs (Tab.~\ref{tab:conceptual}).
ImageWAM~\cite{zhang2026imagewam} replaces video generation with image editing.
LaWAM~\cite{chen2026lawam} predicts compact visual latents instead of explicit RGB frames.
FastWAM~\cite{yuan2026fastwam} omits future prediction at inference and retains it during training.
Light-WAM~\cite{li2026light} directly regresses actions, with future prediction and visual fine-tuning during training.
LeWAM~\cite{fang2026lewam} freezes its vision backbone and uses training-time future prediction and iterative action denoising.
NowWAM~\cite{wang2026nowwam} removes future prediction and iterative action denoising while fine-tuning its vision backbone through current-observation denoising.

These partial simplifications may suggest that not all mechanisms in Sec.~\ref{sec:rw:conventional} are necessary for strong next-action-chunk prediction on seen tasks.
This motivates a more fundamental question: What does a strong WAM actually need?
To study this question, we introduce FAR, which regresses action chunks directly from frozen visual features (Tab.~\ref{tab:conceptual}).
Unlike R3M~\cite{nair2023r3m}, which learns visual representations specifically for robotic manipulation, FAR directly reuses frozen general-purpose visual encoders.
Our results show that good features suffice to learn strong robot policies in this setting.

\subsection{Accelerating WAM inference}

Algorithmic approaches accelerate WAMs by reusing computation across denoising steps or action chunks~\cite{zhao2026faster,zhao2026c3ache} and distilling video and action generation into fewer denoising steps~\cite{akbari2026flash,su2026onestepwam}.
Hardware optimizations further reduce inference latency through compilation, CUDA Graphs, and optimized kernels~\cite{chen2026wamjet}.
RealtimeWAM~\cite{lv2026realtimewam} combines one-step action distillation and asynchronous video-action execution with hardware optimizations.
It is one of the fastest prior WAMs to our knowledge, making it our primary latency baseline for next-action-chunk prediction.

FAR gains algorithmic efficiency from its simple feature-to-action regression recipe, which generates an action chunk in one forward pass.
Even without hardware acceleration, FAR is faster than most baselines under the same timing protocol (Tabs.~\ref{tab:libero},~\ref{tab:robotwin}).
CUDA Graphs, selective compilation, and precomputed task conditions further substantially reduce latency.

\section{Method}
\label{sec:method}

FAR is a simple and fast WAM recipe for next-action-chunk prediction on seen tasks, combining a frozen pretrained vision model with an action model trained from scratch (Fig.~\ref{fig:pipeline}).
It directly regresses action chunks from frozen visual features without future imagination during policy training or inference.
The following subsections describe FAR's pipeline and architecture (Sec.~\ref{sec:method_action}), training objective (Sec.~\ref{sec:method_training}), and inference acceleration (Sec.~\ref{sec:method_inference}).

\begin{figure*}[t]
  \centering
  \includegraphics[width=\textwidth]{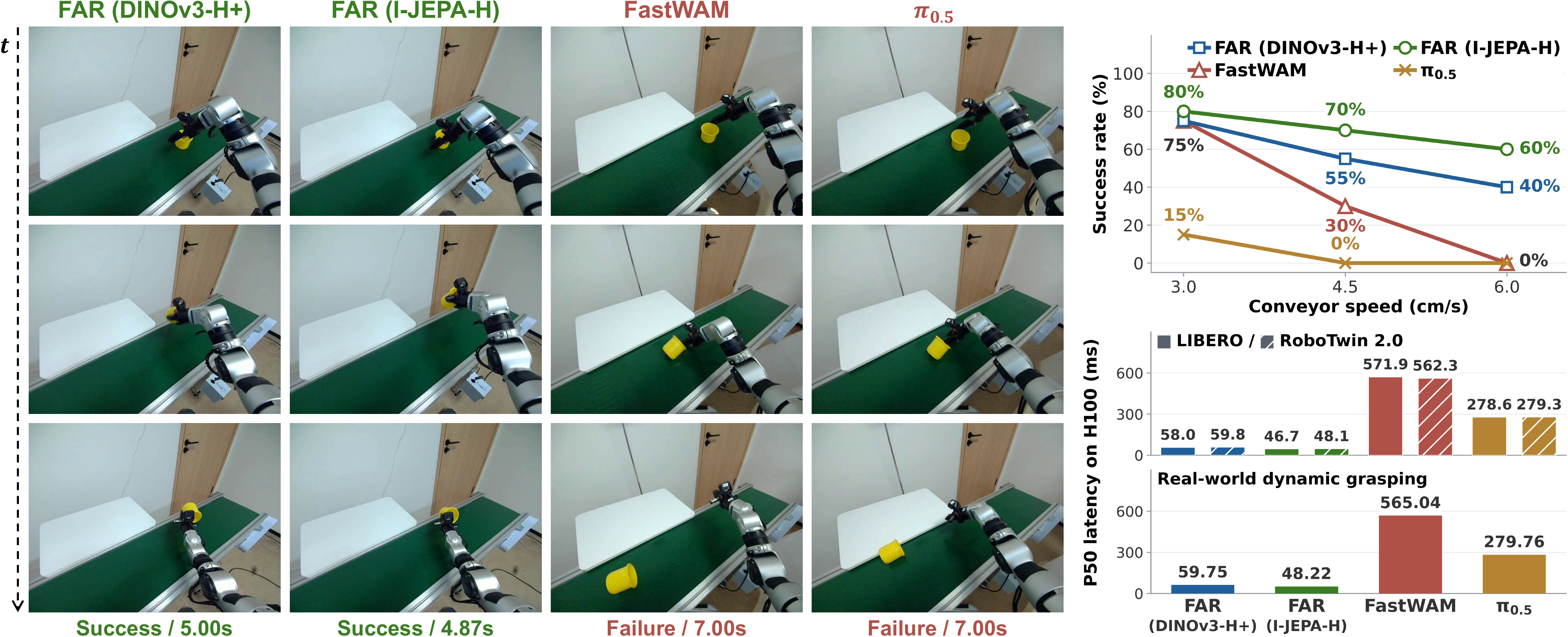}
  \vspace{-.6cm}
  \caption{
  \textbf{Qualitative comparison on real-world dynamic grasping.}
  \textbf{Left:}
  Both FAR variants lift and retain the moving cup (speed: 4.5~cm/s), whereas FastWAM~\cite{yuan2026fastwam} and $\pi_{0.5}$~\cite{intelligence2025pi05} leave it toppled on the conveyor.
  \textbf{Right:} FAR's low latency enables its growing advantage as conveyor speed increases.
  All methods replan from current observations.
  Longer delays therefore lead to larger displacements before action execution, especially at higher conveyor speeds.
  \textbf{Raw video recordings are provided in our supplementary material.}
  }
  \label{fig:qc_real}
  \vspace{-.35cm}
\end{figure*}

\subsection{FAR: feature-to-action regression}
\label{sec:method_action}

Given the current RGB observation $I_t$ and task ID $c$, FAR predicts a chunk of $H$ actions:
\begin{equation}
  \widehat A_t = \pi_\theta(I_t,c) \in \mathbb R^{H\times d_a},
  \label{eq:far_policy}
\end{equation}
where $d_a$ is the action dimension, $\theta$ represents all trainable parameters of FAR, i.e., the parameters of its action model $\phi_{\mathrm{act}}$, and $\widehat A_t$ is the action chunk $\left(\hat{\boldsymbol{a}}_t,\ldots,\hat{\boldsymbol{a}}_{t+H-1}\right)$.

The vision model extracts multi-layer features $F_t=\phi_{\mathrm{vis}}^*(I_t)$ from the current observation $I_t$, where $*$ means all parameters are frozen.
The action model's feature fuser maps the multi-layer features to $N$ visual tokens $Z_t=\psi_{\mathrm{fuse}}(F_t)\in\mathbb R^{N\times d_z}$.
Its task embedder produces a task embedding $\boldsymbol{e}_c=\psi_{\mathrm{task}}(c)\in\mathbb R^{d_c}$ from task ID $c$.

The action transformer $\psi_{\mathrm{tran}}$ is the main component of $\phi_{\mathrm{act}}$.
It comprises several transformer blocks, each with self-attention and feedforward network (FFN) layers~\cite{vaswani2017attention}.
It processes the concatenation of $Z_t$ and blank action tokens $\mathbf 0_{\mathrm a}\in\mathbb R^{H\times d_z}$ representing zero action inputs:
\begin{equation}
  X_t = [\,Z_t;\mathbf 0_{\mathrm a}\,], \ \ \ 
  X'_t = \psi_{\mathrm{tran}}(X_t\mid \boldsymbol{e}_c).
  \label{eq:far_action}
\end{equation}

In each block, self-attention forms Q/K/V from the concatenation of visual and action tokens.
Rotary positional embeddings (RoPE)~\cite{su2024roformer} are applied to Q and K.
The task embedding $\boldsymbol{e}_c$ conditions each transformer block through adaptive LayerNorm (AdaLN)~\cite{perez2018film,peebles2023scalable}, which scales and shifts tokens and gates residual updates.

Finally, the action model's prediction head $\psi_{\mathrm{head}}$ maps the last $H$ tokens of $X'_t$ to actions:
\begin{equation}
  \widehat A_t = \psi_{\mathrm{head}}
    \bigl([X'_t]_H\bigr)\in\mathbb R^{H\times d_a},
  \label{eq:far_action_head}
\end{equation}
where $[\,\cdot\,]_{H}$ selects the last $H$ tokens.
FAR predicts the complete action chunk in one forward pass.

\subsection{Training}
\label{sec:method_training}

With demonstrated actions $A_t = \left(\boldsymbol{a}_t,\ldots,\boldsymbol{a}_{t+H-1}\right)$, we minimize only the mean $L_1$ action error:
\begin{equation}
  \mathcal L_{\mathrm{act}}(\theta) =
  \frac{1}{d_a}\frac{1}{H}\sum_{h=0}^{H-1}
    \lVert\hat{\boldsymbol{a}}_{t+h}-\boldsymbol{a}_{t+h}\rVert_1.
  \label{eq:far_loss}
\end{equation}
We average this loss over the batch and update only the parameters of the action model $\phi_{\mathrm{act}}$, i.e., $\theta$ in Eq.~\ref{eq:far_policy}, while keeping $\phi_{\mathrm{vis}}^*$ frozen.

\subsection{Inference acceleration}
\label{sec:method_inference}

FAR's simple, single-pass action regression is algorithmically efficient and already faster than many baselines under native eager E2E timing (Tabs.~\ref{tab:libero},~\ref{tab:robotwin} and Fig.~\ref{fig:teaser}~C).

CUDA Graphs and selective compilation provide hardware acceleration that further reduces latency substantially.
CUDA Graphs capture visual encoding and action prediction at fixed input shapes.
Each inference copies current inputs into fixed buffers and replays the graph, reducing CPU dispatch and kernel-launch overhead.
Selective compilation combines small operations into fewer GPU kernels, reducing kernel launches and intermediate memory traffic.
During hardware optimization, we retain the native precision and require full action chunks stay bitwise identical to the original native eager outputs.

\section{Experiments}
\label{sec:experiments}

\subsection{Experimental setup}
\label{sec:exp_setup}

\noindent\textbf{Simulated benchmarks.}
Our main quantitative evaluation uses LIBERO~\cite{liu2023libero} and RoboTwin~2.0~\cite{chen2025robotwin}.
On LIBERO, we evaluate all 40 single-arm tasks in the Spatial, Object, Goal, and Long suites, using 50 fixed initial states per task (2,000 episodes).
On RoboTwin~2.0, we evaluate all 50 bimanual tasks under Clean and Random conditions, using 100 fixed cases per task per condition (10,000 episodes).

\noindent\textbf{Training protocol (simulated benchmarks).}
We train FAR on the training sets of both benchmarks, comprising 1,693 LIBERO demonstrations and 27,500 RoboTwin~2.0 demonstrations.
For each configuration, we freeze the vision model and train only the action model from scratch with AdamW~\cite{loshchilov2017decoupled}, using only an $L_1$ action loss and maintaining an exponential moving average (EMA) of its weights.
We train for 10 epochs by default.
The global batch size and peak learning rate are 256 and $3\times10^{-5}$ on LIBERO, and 1,024 and $1\times10^{-4}$ on RoboTwin~2.0.
Estimated training time is 2$\sim$4 hours on 8 A100-SXM4-80GB GPUs for LIBERO and 4$\sim$10 hours on 8$\times$8 A100-SXM4-80GB GPUs for RoboTwin~2.0.

\noindent\textbf{Evaluation protocol (simulated benchmarks).}
We report success rate (SR, \%) as the percentage of successful episodes.
Average SR is the mean over four LIBERO suites or two RoboTwin~2.0 conditions.
We evaluate all FAR variants and baselines ourselves on A100-SXM4-80GB GPUs, using the same initial states and success criteria.
On LIBERO, we allow 400 control steps for Spatial/Object/Goal and 700 for Long, excluding 30 initial settling steps.
On RoboTwin~2.0, we use the official task-specific limits of 400$\sim$1,700 control steps.
RGB observations comprise external and wrist views on LIBERO, and a head view and two wrist views on RoboTwin~2.0.

Under this shared evaluation protocol, we retain each baseline's official inference settings.
FAR executes 10 actions between replans on LIBERO and 24 on RoboTwin~2.0.
ImageWAM~\cite{zhang2026imagewam} executes 12 and 16.
LaWAM~\cite{chen2026lawam} executes 8 and 36.
FasterWAM~\cite{zhao2026faster} executes 28 on RoboTwin~2.0.

In the main comparisons (Tabs.~\ref{tab:libero},~\ref{tab:robotwin}), we also measure native eager E2E latency per action chunk on one H100-80GB-HBM3 GPU at batch size~1.
We report the median (P50) CUDA-synchronized wall-clock time from CPU observations to CPU actions, including I/O processing and task conditioning.
All methods retain their native precision, without the hardware optimizations described in Sec.~\ref{sec:method_inference}.
Model size counts both frozen and trainable parameters in the vision and action models.

\noindent\textbf{Baselines (simulated benchmarks).}
Across the two simulated benchmarks (Tabs.~\ref{tab:libero},~\ref{tab:robotwin}), we compare with nine WAMs: Motus~\cite{bi2025motusunifiedlatentaction}, Cosmos Policy~\cite{kim2026cosmos}, LingBot-VA~\cite{lingbot-va2026}, FastWAM~\cite{yuan2026fastwam}, FasterWAM~\cite{zhao2026faster}, LaWAM~\cite{chen2026lawam}, ImageWAM~\cite{zhang2026imagewam}, LeWAM~\cite{fang2026lewam}, and NowWAM~\cite{wang2026nowwam}.
We also compare with six VLAs: $\pi_0$~\cite{black2024pi0}, $\pi_{0.5}$~\cite{intelligence2025pi05}, GR00T N1.7~\cite{gr00tn1_2025}, OpenVLA-OFT~\cite{kim2025fine}, X-VLA~\cite{zheng2025x}, and LingBot-VLA~\cite{wu2026pragmatic}.

For the acceleration experiments, we compare with both FastWAM and FasterWAM variants of RealtimeWAM~\cite{lv2026realtimewam}, one of the fastest publicly released WAMs to our knowledge.
Both variants match FAR's execution intervals of 10 and 24 actions on LIBERO and RoboTwin~2.0, respectively.

\begin{figure}[t]
  \centering
  \includegraphics[width=\linewidth]{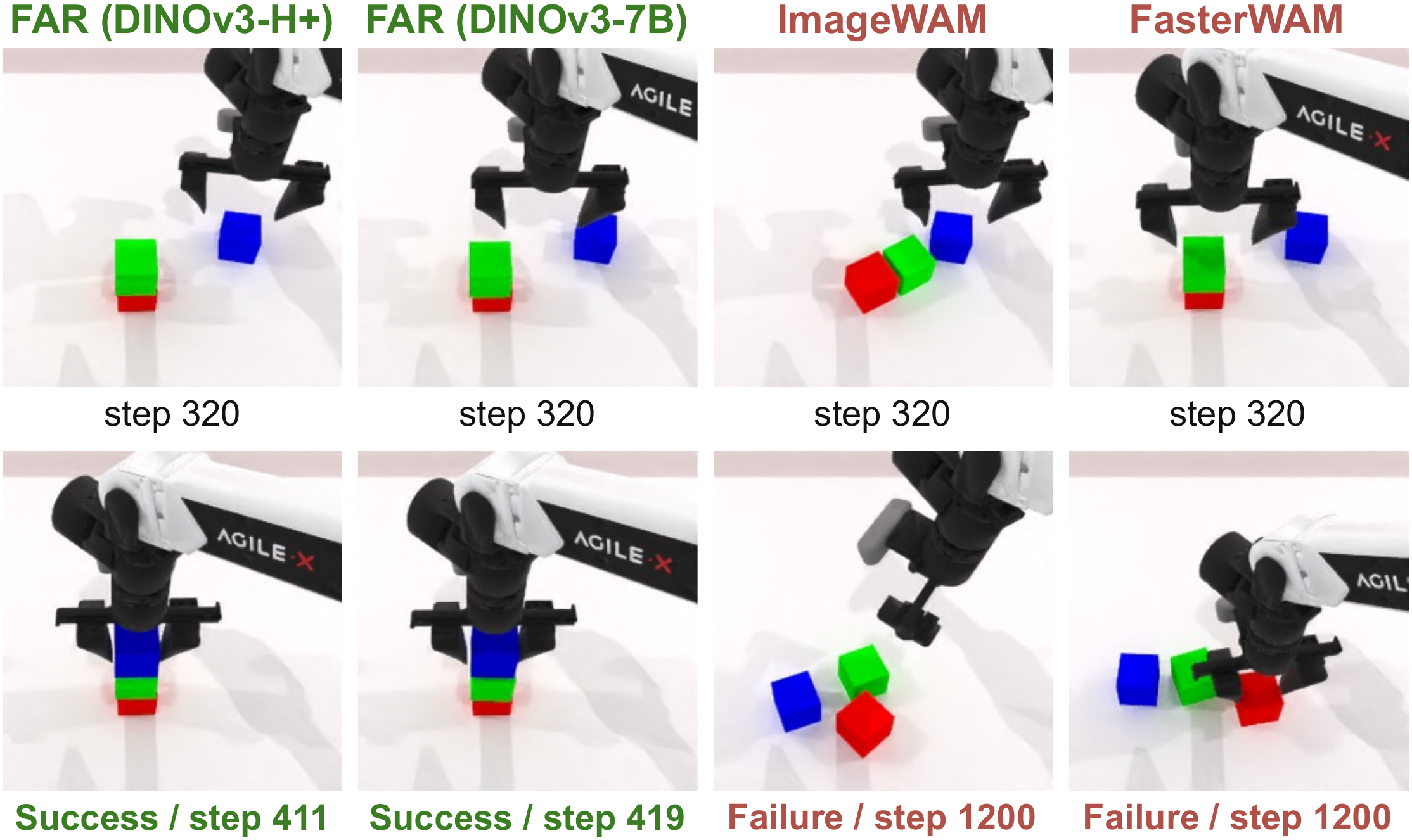}
  \vspace{-.6cm}
  \caption{
  \textbf{Qualitative comparisons on RoboTwin~2.0~\cite{chen2025robotwin}.}
  Each comparison starts from the same initial scene.
  The top row shows intermediate states after 320 control steps, and the bottom row shows terminal states.
  Both FAR variants succeed, while the baselines exhaust the step budget.
  }
  \label{fig:qc_sim}
  \vspace{-.35cm}
\end{figure}

\begin{table*}[t]
  \caption{
\textbf{Main quantitative comparison on LIBERO~\cite{liu2023libero}.}
FAR (I-JEPA-H) achieves an average SR of 98.50\%, comparable to leading WAMs LaWAM~\cite{chen2026lawam} (98.80\%) and FasterWAM~\cite{zhao2026faster} (98.75\%).
FAR takes 46.74~ms per chunk, about $5\times$ faster than LaWAM (232.69~ms) and $9\times$ faster than FasterWAM (428.86~ms).
We evaluate all 40 tasks on A100 with 50 fixed initial states per task (2,000 episodes).
Latency is the median (P50) native eager end-to-end (E2E) time on one H100 at batch size~1, without hardware acceleration.
We time each fresh action chunk from CPU observations to CPU actions, including I/O processing and task conditioning.
Model size counts all vision and action parameters in billions.
\best{Bold} and \second{underlined} results mark the best and second best per column.
}
\vspace{-.01cm}
\vspace{-.20cm}
  \label{tab:libero}
  \centering
  \footnotesize
  \setlength{\tabcolsep}{3pt}
  \renewcommand{\arraystretch}{1.08}
  \begin{tabular*}{\textwidth}{@{\extracolsep{\fill}}lccccccc@{}}
    \toprule
    & \multicolumn{5}{c}{Success rate (\%) $\uparrow$} & \multicolumn{1}{c}{E2E P50 latency} & \multicolumn{1}{c}{Model size} \\
    \cmidrule(lr){2-6}
    Method & \multicolumn{1}{c}{Spatial} & \multicolumn{1}{c}{Object} & \multicolumn{1}{c}{Goal} & \multicolumn{1}{c}{Long} & \multicolumn{1}{c}{Average} & \multicolumn{1}{c}{H100 (ms) $\downarrow$} & \multicolumn{1}{c}{(B) $\downarrow$} \\
    \midrule
    $\pi_0$~\cite{black2024pi0} & 96.80 & 99.20 & 91.60 & 83.00 & 92.65 & 240.34 & 3 \\
    GR00T N1.7~\cite{gr00tn1_2025} & 96.80 & 98.80 & 97.00 & 90.80 & 95.85 & 146.91 & 3 \\
    X-VLA~\cite{zheng2025x} & 97.00 & 98.80 & 96.60 & 96.20 & 97.15 & 136.28 & 0.9 \\
    OpenVLA-OFT~\cite{kim2025fine} & 97.80 & 98.60 & 98.40 & 95.00 & 97.45 & 90.01 & 8 \\
    $\pi_{0.5}$~\cite{intelligence2025pi05} & 98.20 & 99.00 & 98.20 & 96.20 & 97.90 & 278.63 & 3 \\
    \midrule
    LingBot-VA~\cite{lingbot-va2026} & 93.80 & 99.20 & 93.80 & 97.20 & 96.00 & 4131.02 & 5 \\
    FastWAM~\cite{yuan2026fastwam} & 97.00 & 99.40 & 96.00 & 93.40 & 96.45 & 571.91 & 6 \\
    ImageWAM~\cite{zhang2026imagewam} & 96.20 & 99.60 & 98.00 & 96.20 & 97.50 & 311.68 & 5 \\
    Motus~\cite{bi2025motusunifiedlatentaction} & 96.80 & \second{99.80} & 96.60 & \second{97.60} & 97.70 & 2824.22 & 8 \\
    Cosmos Policy~\cite{kim2026cosmos} & 96.60 & \second{99.80} & 98.00 & \best{98.00} & 98.10 & 532.42 & 2 \\
    NowWAM~\cite{wang2026nowwam} & \second{99.20} & \best{100.00} & \best{99.80} & 95.00 & 98.50 & 90.35 & 3 \\
    FasterWAM~\cite{zhao2026faster} & \best{99.60} & \second{99.80} & 98.00 & \second{97.60} & \second{98.75} & 428.86 & 6 \\
    LaWAM~\cite{chen2026lawam} & 98.80 & 99.60 & 98.80 & \best{98.00} & \best{98.80} & 232.69 & 2 \\
    \midrule
    FAR (Wan2.2 I2V) & 96.40 & \best{100.00} & 96.80 & 79.40 & 93.15 & 40.77 & \second{0.5} \\
    FAR (MiniMaxH3 FL2VA) & 98.40 & 99.40 & 96.80 & 83.20 & 94.45 & \second{39.95} & 0.6 \\
    FAR (FLUX.2 Klein) & 96.20 & \second{99.80} & 96.00 & 90.60 & 95.65 & \best{37.22} & \best{0.4} \\
    FAR (DINOv3-7B) & 98.40 & \best{100.00} & 98.40 & 89.20 & 96.50 & 70.92 & 7 \\
    FAR (V-JEPA2-H) & 98.60 & \best{100.00} & 98.80 & 94.20 & 97.90 & 103.67 & 1 \\
    FAR (DINOv3-H+) & 99.00 & \best{100.00} & 98.20 & 94.60 & 97.95 & 57.97 & 1 \\
    FAR (I-JEPA-H) & 99.00 & \best{100.00} & \second{99.00} & 96.00 & 98.50 & 46.74 & 1 \\
    \bottomrule
  \end{tabular*}
\vspace{-.01cm}
\vspace{-.150cm}
\end{table*}

\newcommand{\liberoAccelerationTable}{
\begin{table}[t]
  \caption{\textbf{Accelerating FAR on LIBERO~\cite{liu2023libero}.}
    Latency is P50 (ms) per action chunk on one H100 at batch size~1.
    G\&C applies CUDA Graphs and selective compilation, with task conditions recomputed per request.
    Precomp.\ additionally caches task conditions.
    No I/O further excludes external preprocessing and postprocessing from E2E timing.
    Accelerated FAR retains native precision and produces action chunks bitwise identical to those from native eager inference.}
  \label{tab:libero_acceleration}
\vspace{-.20cm}
  \centering
  \footnotesize
  \setlength{\tabcolsep}{2pt}
  \renewcommand{\arraystretch}{1.12}
  \begin{tabular*}{\columnwidth}{@{\extracolsep{\fill}}lcccc@{}}
    \toprule
    & \multicolumn{3}{c}{E2E} & \\
    \cmidrule(lr){2-4}
    Method & Eager & +G\&C & +Precomp. & No I/O \\
    \midrule
    FAR (Wan2.2 I2V) & 40.77 & 12.99 & 12.39 & 10.25 \\
    FAR (MiniMaxH3 FL2VA) & \second{39.95} & 17.01 & 16.40 & 14.28 \\
    FAR (FLUX.2 Klein) & \best{37.22} & 17.90 & 17.42 & 15.20 \\
    FAR (DINOv3-7B) & 70.92 & 22.55 & 22.17 & 19.84 \\
    FAR (V-JEPA2-H) & 103.67 & 16.79 & 16.13 & 13.92 \\
    FAR (DINOv3-H+) & 57.97 & \second{10.62} & \second{10.04} & \second{7.94} \\
    FAR (I-JEPA-H) & 46.74 & \best{8.42} & \best{7.81} & \best{5.70} \\
    \bottomrule
  \end{tabular*}
\end{table}
}

\newcommand{\liberoEfficiencyTable}{
\begin{table}[t]
  \caption{\textbf{FAR vs.~RealtimeWAM~\cite{lv2026realtimewam} on LIBERO~\cite{liu2023libero}.}
    SR is the mean over four suites.
    Latency is P50 (ms) per action chunk on one H100 at batch size~1.
    All methods use precomputed task conditions.
    FAR uses the hardware optimizations in Tab.~\ref{tab:libero_acceleration}, while RealtimeWAM uses its official acceleration pipeline.
    No I/O further excludes external preprocessing and postprocessing from E2E timing.}
  \label{tab:libero_efficiency}
\vspace{-.20cm}
  \centering
  \footnotesize
  \setlength{\tabcolsep}{2pt}
  \renewcommand{\arraystretch}{1.12}
  \begin{tabular*}{\columnwidth}{@{\extracolsep{\fill}}lcccc@{}}
    \toprule
    & & \multicolumn{2}{c}{P50 latency (ms) $\downarrow$} & \\
    \cmidrule(lr){3-4}
    Method & SR (\%) $\uparrow$ & E2E & No I/O & Size (B) $\downarrow$ \\
    \midrule
    \shortstack[l]{RealtimeWAM\\(FastWAM)~\cite{lv2026realtimewam}} & 96.20 & 14.70 & 11.63 & 6 \\
    \shortstack[l]{RealtimeWAM\\(FasterWAM)~\cite{lv2026realtimewam}} & \best{98.70} & 18.66 & 15.59 & 6 \\
    \midrule
    FAR (Wan2.2 I2V) & 93.15 & 12.39 & 10.25 & \second{0.5} \\
    FAR (MiniMaxH3 FL2VA) & 94.45 & 16.40 & 14.28 & 0.6 \\
    FAR (FLUX.2 Klein) & 95.65 & 17.42 & 15.20 & \best{0.4} \\
    FAR (DINOv3-7B) & 96.50 & 22.17 & 19.84 & 7 \\
    FAR (V-JEPA2-H) & 97.90 & 16.13 & 13.92 & 1 \\
    FAR (DINOv3-H+) & 97.95 & \second{10.04} & \second{7.94} & 1 \\
    FAR (I-JEPA-H) & \second{98.50} & \best{7.81} & \best{5.70} & 1 \\
    \bottomrule
  \end{tabular*}
\end{table}
}

\noindent\textbf{FAR implementation.}
FAR uses seven visual encoders pretrained for general visual tasks, as listed in Sec.~\ref{sec:intro}.
To encode current observations directly without future prediction, we use only the V-JEPA2-H~\cite{assran2025vjepa2} encoder, omitting its predictor, and only the VAE encoders of Wan2.2 I2V~\cite{wan2025wan}, MiniMaxH3 FL2VA~\cite{minimax2026h3}, and FLUX.2 Klein~\cite{blackforestlabs2026flux2klein}.
The input resolution is $224\times224$ for FAR (I-JEPA-H) and $256\times256$ for the others.
FAR (V-JEPA2-H) receives two identical frames of the current observation.

Following Sec.~\ref{sec:method_action}, the feature fuser $\psi_{\mathrm{fuse}}$ turns multi-layer features into $N=256$ visual tokens with $d_z=1280$.
The task embedder $\psi_{\mathrm{task}}$ maps task IDs to embeddings with $d_c=1280$.
The action transformer $\psi_{\mathrm{tran}}$ has 12 blocks.
The prediction head $\psi_{\mathrm{head}}$ is a light MLP that maps action tokens to end-effector and gripper commands on LIBERO ($d_a=7$), or absolute joint and gripper commands on RoboTwin~2.0 ($d_a=14$).
The default prediction horizon is $H=16$ on LIBERO and $H=32$ on RoboTwin~2.0.
We regress actions in normalized space and denormalize the predicted actions before execution.

\noindent\textbf{Real-world benchmark \& evaluation protocol.}
We built a conveyor-grasping platform following Long-WAM~\cite{huang2026longwam}, where a Unitree G1 must grasp and lift a moving yellow cup (Fig.~\ref{fig:qc_real}).
FAR takes current RGB images from the head and two wrist cameras, without observation history or robot state.
It predicts chunks of $H=32$ absolute actions, each with $d_a=16$ dimensions for 14 arm joints and two grippers.
We evaluate three conveyor speeds, 3.0, 4.5, and 6.0~cm/s, with 20 trials per method at each speed.
We report successful grasps out of 20 for FAR (I-JEPA-H), FAR (DINOv3-H+), FastWAM~\cite{yuan2026fastwam}, and $\pi_{0.5}$~\cite{intelligence2025pi05} (Tab.~\ref{tab:realworld}).

\noindent\textbf{Real-world training protocol.}
We fine-tune all four models from their respective RoboTwin~2.0 checkpoints using 50 demonstrations following their official training protocols.
For FAR, we update only the action models with an $L_1$ loss while keeping the vision backbones frozen.

\subsection{Simulated policy performance}
\label{sec:exp_results}

\noindent\textbf{Quantitative comparison.}
FAR achieves success rates comparable to leading WAMs on both LIBERO~\cite{liu2023libero} and RoboTwin~2.0~\cite{chen2025robotwin} (Tabs.~\ref{tab:libero},~\ref{tab:robotwin}).
On LIBERO~\cite{liu2023libero}, FAR (I-JEPA-H) reaches an average SR of 98.50\%, comparable to LaWAM~\cite{chen2026lawam} (98.80\%) and FasterWAM~\cite{zhao2026faster} (98.75\%).
On RoboTwin~2.0~\cite{chen2025robotwin}, FAR (DINOv3-H+) reaches 93.30\% on Clean and 92.70\% on Random.
Its average SR of 93.00\% is comparable to ImageWAM~\cite{zhang2026imagewam} (93.45\%).
Both configurations also outperform the strongest VLA in their respective comparisons: $\pi_{0.5}$~\cite{intelligence2025pi05} (97.90\%) on LIBERO and LingBot-VLA~\cite{wu2026pragmatic} (86.71\%) on RoboTwin~2.0.
These results support our central finding: good frozen visual features suffice to learn strong policies for next-action-chunk prediction on familiar tasks through direct action regression, without downstream visual fine-tuning, future imagination, or iterative action denoising.
In Tab.~\ref{tab:libero}, FAR (I-JEPA-H) achieves 96.00\% SR on LIBERO Long, below the 98.00\% of LaWAM and Cosmos Policy, despite comparable average SRs.
We therefore do not claim that these mechanisms are unnecessary for all tasks or benchmarks, particularly on long-horizon tasks.

\begin{table*}[t]
  \caption{
\textbf{Main quantitative comparison on RoboTwin~2.0~\cite{chen2025robotwin}.}
FAR (DINOv3-H+) achieves an average SR of 93.00\%, comparable to the leading WAM, ImageWAM~\cite{zhang2026imagewam} (93.45\%).
FAR is about $5\times$ faster under native eager E2E timing (59.82 vs.\ 314.73~ms).
We evaluate all 50 tasks across Clean and Random conditions, with 100 fixed cases per task and condition (10,000 episodes).
Timing, model size, and notation follow Tab.~\ref{tab:libero}.
}
\vspace{-.20cm}
  \label{tab:robotwin}
  \centering
  \footnotesize
  \setlength{\tabcolsep}{3pt}
  \renewcommand{\arraystretch}{1.08}
  \begin{tabular*}{\textwidth}{@{\extracolsep{\fill}}lccccc@{}}
    \toprule
    & \multicolumn{3}{c}{Success rate (\%) $\uparrow$} & \multicolumn{1}{c}{E2E P50 latency} & \multicolumn{1}{c}{Model size} \\
    \cmidrule(lr){2-4}
    Method & \multicolumn{1}{c}{Clean} & \multicolumn{1}{c}{Random} & \multicolumn{1}{c}{Average} & \multicolumn{1}{c}{H100 (ms) $\downarrow$} & \multicolumn{1}{c}{(B) $\downarrow$} \\
    \midrule
    $\pi_0$~\cite{black2024pi0} & 65.92 & 58.40 & 62.16 & 247.30 & 3 \\
    X-VLA~\cite{zheng2025x} & 72.80 & 72.84 & 72.82 & 143.97 & 0.9 \\
    $\pi_{0.5}$~\cite{intelligence2025pi05} & 82.74 & 76.76 & 79.75 & 279.30 & 3 \\
    LingBot-VLA~\cite{wu2026pragmatic} & 87.24 & 86.18 & 86.71 & 750.74 & 4 \\
    \midrule
    Motus~\cite{bi2025motusunifiedlatentaction} & 87.66 & 85.30 & 86.48 & 2869.14 & 8 \\
    LingBot-VA~\cite{lingbot-va2026} & 90.58 & 90.72 & 90.65 & 4575.06 & 5 \\
    LaWAM~\cite{chen2026lawam} & 92.88 & 89.22 & 91.05 & 228.57 & 2 \\
    FastWAM~\cite{yuan2026fastwam} & 91.76 & 90.64 & 91.20 & 562.31 & 6 \\
    LeWAM~\cite{fang2026lewam} & 91.90 & 90.66 & 91.28 & 179.80 & 1 \\
    FasterWAM~\cite{zhao2026faster} & 92.86 & 91.90 & 92.38 & 421.60 & 6 \\
    ImageWAM~\cite{zhang2026imagewam} & \best{93.62} & \best{93.28} & \best{93.45} & 314.73 & 5 \\
    \midrule
    FAR (Wan2.2 I2V) & 87.04 & 82.06 & 84.55 & 42.43 & \second{0.5} \\
    FAR (MiniMaxH3 FL2VA) & 88.40 & 85.26 & 86.83 & \second{40.49} & 0.6 \\
    FAR (V-JEPA2-H) & 90.70 & 89.14 & 89.92 & 103.82 & 1 \\
    FAR (FLUX.2 Klein) & 91.88 & 89.62 & 90.75 & \best{37.81} & \best{0.4} \\
    FAR (I-JEPA-H) & 92.60 & 90.42 & 91.51 & 48.06 & 1 \\
    FAR (DINOv3-7B) & 93.02 & 92.44 & 92.73 & 70.35 & 7 \\
    FAR (DINOv3-H+) & \second{93.30} & \second{92.70} & \second{93.00} & 59.82 & 1 \\
    \bottomrule
  \end{tabular*}
\vspace{-.150cm}
\end{table*}

\newcommand{\robotwinAccelerationTable}{
\begin{table}[t]
  \caption{\textbf{Accelerating FAR on RoboTwin~2.0~\cite{chen2025robotwin}.}
    Settings and column definitions follow Tab.~\ref{tab:libero_acceleration}.}
  \label{tab:robotwin_acceleration}
\vspace{-.20cm}
  \centering
  \footnotesize
  \setlength{\tabcolsep}{2pt}
  \renewcommand{\arraystretch}{1.12}
  \begin{tabular*}{\columnwidth}{@{\extracolsep{\fill}}lcccc@{}}
    \toprule
    & \multicolumn{3}{c}{E2E} & \\
    \cmidrule(lr){2-4}
    Method & Eager & +G\&C & +Precomp. & No I/O \\
    \midrule
    FAR (Wan2.2 I2V) & 42.43 & 13.66 & 13.02 & 10.25 \\
    FAR (MiniMaxH3 FL2VA) & \second{40.49} & 17.75 & 17.09 & 14.35 \\
    FAR (V-JEPA2-H) & 103.82 & 17.44 & 16.72 & 13.99 \\
    FAR (FLUX.2 Klein) & \best{37.81} & 18.76 & 18.02 & 15.22 \\
    FAR (I-JEPA-H) & 48.06 & \best{9.07} & \best{8.54} & \best{5.72} \\
    FAR (DINOv3-7B) & 70.35 & 23.31 & 22.80 & 19.95 \\
    FAR (DINOv3-H+) & 59.82 & \second{11.33} & \second{10.70} & \second{7.93} \\
    \bottomrule
  \end{tabular*}
\vspace{-.150cm}
\end{table}
}

\newcommand{\robotwinEfficiencyTable}{
\begin{table}[t]
  \caption{\textbf{FAR vs.~RealtimeWAM~\cite{lv2026realtimewam} on RoboTwin~2.0~\cite{chen2025robotwin}.}
  SR is the mean over Clean and Random.
    Settings and column definitions follow Tab.~\ref{tab:libero_efficiency}.}
  \label{tab:robotwin_efficiency}
\vspace{-.20cm}
  \centering
  \footnotesize
  \setlength{\tabcolsep}{2pt}
  \renewcommand{\arraystretch}{1.12}
  \begin{tabular*}{\columnwidth}{@{\extracolsep{\fill}}lcccc@{}}
    \toprule
    & & \multicolumn{2}{c}{P50 latency (ms) $\downarrow$} & \\
    \cmidrule(lr){3-4}
    Method & SR (\%) $\uparrow$ & E2E & No I/O & Size (B) $\downarrow$ \\
    \midrule
    \shortstack[l]{RealtimeWAM\\(FastWAM)~\cite{lv2026realtimewam}} & 90.01 & 15.13 & 12.65 & 6 \\
    \shortstack[l]{RealtimeWAM\\(FasterWAM)~\cite{lv2026realtimewam}} & 91.33 & 19.41 & 16.87 & 6 \\
    \midrule
    FAR (Wan2.2 I2V) & 84.55 & 13.02 & 10.25 & \second{0.5} \\
    FAR (MiniMaxH3 FL2VA) & 86.83 & 17.09 & 14.35 & 0.6 \\
    FAR (V-JEPA2-H) & 89.92 & 16.72 & 13.99 & 1 \\
    FAR (FLUX.2 Klein) & 90.75 & 18.02 & 15.22 & \best{0.4} \\
    FAR (I-JEPA-H) & 91.51 & \best{8.54} & \best{5.72} & 1 \\
    FAR (DINOv3-7B) & \second{92.73} & 22.80 & 19.95 & 7 \\
    FAR (DINOv3-H+) & \best{93.00} & \second{10.70} & \second{7.93} & 1 \\
    \bottomrule
  \end{tabular*}
\vspace{-.150cm}
\end{table}
}

\begin{table}[t]
  \caption{
  \textbf{Real-world dynamic grasping.}
    A Unitree G1 grasps a cup from a moving conveyor belt.
    We report the number of successful grasps out of 20 per method at each speed.
    \best{Bold} and \second{underlined} results mark the best and second best per column.
    }
  \label{tab:realworld}
  \vspace{-.20cm}
  \centering
  \footnotesize
  \setlength{\tabcolsep}{3pt}
  \renewcommand{\arraystretch}{1.08}
  \begin{tabular*}{\columnwidth}{@{\extracolsep{\fill}}lccc@{}}
    \toprule
    & \multicolumn{3}{c}{Conveyor speed (cm/s)} \\
    \cmidrule(lr){2-4}
    Method & 3.0 & 4.5 & 6.0 \\
    \midrule
    $\pi_{0.5}$~\cite{intelligence2025pi05} & 3/20 & 0/20 & 0/20 \\
    FastWAM~\cite{yuan2026fastwam} & \second{15/20} & 6/20 & 0/20 \\
    \midrule
    FAR (DINOv3-H+) & \second{15/20} & \second{11/20} & \second{8/20} \\
    FAR (I-JEPA-H) & \best{16/20} & \best{14/20} & \best{12/20} \\
    \bottomrule
  \end{tabular*}
  \vspace{-.150cm}
\end{table}

\noindent\textbf{Qualitative comparison.}
Fig.~\ref{fig:qc_sim} compares selected RoboTwin~2.0 rollouts from the same initial scene.
Both FAR variants build the required three-block tower, while ImageWAM~\cite{zhang2026imagewam} and FasterWAM~\cite{zhao2026faster} end with separate blocks.
FAR completes these successive interactions by replanning from current observations alone, without explicit future imagination or observation history.

\noindent\textbf{Ablation on visual encoders.}
\label{sec:exp_encoders}
FAR generally achieves higher SR with JEPA and DINO encoders than with visual encoders from generative models (Tabs.~\ref{tab:libero},~\ref{tab:robotwin}).
On LIBERO~\cite{liu2023libero}, all four JEPA/DINO configurations reach 96.50$\sim$98.50\% average SR, above the other three configurations at 93.15$\sim$95.65\%.
On RoboTwin~2.0~\cite{chen2025robotwin}, FAR (DINOv3-H+) and FAR (DINOv3-7B) lead among FAR variants at 93.00\% and 92.73\% average SR, respectively, while the encoders from generative models reach 84.55$\sim$90.75\%.

This trend is consistent with their pretraining objectives.
The visual encoders of the three generative models compress RGB images into latents and are trained with reconstruction losses~\cite{wan2025wan,minimax2026h3,blackforestlabs2026flux2klein}.
During pretraining, JEPA predicts representations of masked image or video regions~\cite{assran2023ijepa,assran2025vjepa2}, while DINO learns representations of whole images and individual patches through teacher-student training~\cite{simeoni2025dinov3}.
These objectives may make object and spatial information more accessible to the action model, making it easier to learn strong policies from frozen visual features.
Good RGB reconstruction does not necessarily yield equally useful features for direct action regression.

\subsection{Real-world policy performance}
\label{sec:exp_real-world}

\noindent\textbf{Quantitative comparison.}
FAR (I-JEPA-H) achieves 80\%, 70\%, and 60\% SR at 3.0, 4.5, and 6.0~cm/s, respectively (Tab.~\ref{tab:realworld}), outperforming both FastWAM~\cite{yuan2026fastwam} and $\pi_{0.5}$~\cite{intelligence2025pi05} at all speeds.
FAR (DINOv3-H+) achieves 75\%, 55\%, and 40\% SR at the same speeds.
It outperforms FastWAM at 4.5 and 6.0~cm/s and $\pi_{0.5}$ at all three speeds.
At 6.0~cm/s, FAR succeeds in 12 of 20 trials with I-JEPA-H and 8 with DINOv3-H+, while both baselines fail in all 20 trials.

From 3.0 to 6.0~cm/s, SR drops by 25\% and 47\% for FAR (I-JEPA-H) and FAR (DINOv3-H+), compared with 100\% for both FastWAM and $\pi_{0.5}$.
FAR's low latency helps explain its growing advantage as conveyor speed increases.
All methods replan from current observations, but the cup continues moving during inference.
At 6.0~cm/s, the median H100 latencies in Fig.~\ref{fig:qc_real} correspond to about 0.29~cm of cup displacement during inference for FAR (I-JEPA-H) and 0.36~cm for FAR (DINOv3-H+).
For FastWAM and $\pi_{0.5}$, these distances are 3.39~cm and 1.68~cm.
Longer delays therefore cause larger displacements before execution, especially at higher conveyor speeds.

\noindent\textbf{Qualitative comparison.}
In Fig.~\ref{fig:qc_real}, both FAR variants successfully grasp, lift, and retain the moving cup at a conveyor speed of 4.5~cm/s.
In the illustrated FastWAM and $\pi_{0.5}$ trials, the cups are toppled and left on the belt.

\subsection{Inference acceleration}
\label{sec:exp_efficiency}

\noindent\textbf{Native eager inference.}
FAR's simple recipe is algorithmically efficient: it regresses each action chunk in one forward pass, without future imagination or iterative action denoising.
Under native eager E2E timing, six of FAR's seven configurations are faster than all baselines in Tabs.~\ref{tab:libero} and~\ref{tab:robotwin}.
FAR's configurations with the highest SR take 46.74~ms with I-JEPA-H on LIBERO and 59.82~ms with DINOv3-H+ on RoboTwin~2.0.
These latencies correspond to $4.98\times$ and $5.26\times$ speedups over the leading baselines on LIBERO and RoboTwin~2.0.

\liberoAccelerationTable
\robotwinAccelerationTable

\noindent\textbf{Hardware acceleration.}
Tabs.~\ref{tab:libero_acceleration} and~\ref{tab:robotwin_acceleration} show the cumulative gains from hardware optimization (CUDA Graphs \& selective compilation, Sec.~\ref{sec:method_inference}) and task condition precomputation.
All accelerated FAR variants in Tabs.~\ref{tab:libero_acceleration} and~\ref{tab:robotwin_acceleration} retain native precision and recompute visual features on every request.
Their complete action chunks are also bitwise identical to those from native eager inference.
Task condition precomputation reuses task embeddings and their AdaLN modulation values within each task.
E2E timing spans CPU observations to CPU actions.
No I/O excludes external preprocessing and postprocessing.
These optimizations reduce FAR (I-JEPA-H)'s E2E latency from 46.74 to 7.81~ms on LIBERO and from 48.06 to 8.54~ms on RoboTwin~2.0.

We further compare FAR with both variants of RealtimeWAM~\cite{lv2026realtimewam} in Tabs.~\ref{tab:libero_efficiency} and~\ref{tab:robotwin_efficiency}.
FAR uses the optimizations described above, while RealtimeWAM uses its official acceleration pipeline.
All variants use precomputed task conditions and the same E2E and I/O-excluded timing protocols on one H100-80GB-HBM3 at batch size~1.
On LIBERO, FAR (I-JEPA-H) takes 7.81~ms E2E vs.\ 18.66~ms for RealtimeWAM (FasterWAM), at 98.50\% vs.\ 98.70\% SR.
With I/O excluded, it takes 5.70 vs.\ 15.59~ms, a $2.74\times$ speedup.
On RoboTwin~2.0, FAR (DINOv3-H+) takes 10.70~ms E2E vs.\ 19.41~ms for the same RealtimeWAM variant, while achieving 93.00\% vs.\ 91.33\% SR.
With I/O excluded, it takes 7.93 vs.\ 16.87~ms, a $2.13\times$ speedup.

\liberoEfficiencyTable
\robotwinEfficiencyTable

\section{Conclusion}
\label{sec:conclusion}

We ask what a strong WAM actually needs for next-action-chunk prediction on seen tasks.
Are downstream visual fine-tuning, future imagination, and iterative action denoising necessary in this setting?
FAR shows that good frozen visual features suffice to learn strong policies, through direct action regression with only an $L_1$ loss.
It predicts each action chunk in one forward pass, without future imagination or iterative action denoising, and requires no downstream visual fine-tuning.
Across seven pretrained generalist visual encoders, FAR's best configurations achieve 98.50\% success on LIBERO~\cite{liu2023libero} and 93.00\% on RoboTwin~2.0~\cite{chen2025robotwin}, comparable to leading WAMs.
This direct regression also yields substantially lower native eager E2E latency than most baselines.
With hardware acceleration, FAR's fastest configurations achieve median latencies of 5.70~ms on LIBERO and 5.72~ms on RoboTwin~2.0 (H100, I/O excluded).
Real-world conveyor grasping further demonstrates FAR's effectiveness in dynamic manipulation.

\noindent\textbf{Limitation and future work.}~Our experiments use task IDs, evaluate on seen tasks, and focus on short-horizon next-action-chunk prediction.
Future work could combine an intelligent but slow agentic ``cerebrum'' for high-level decisions with FAR as the ``cerebellum'' for high-frequency execution, supporting long-horizon, generalizable, and natural-language control.

\section{LLM Usage Statement}

We use GPT-6 Astra~\cite{openai2026gpt6astra} to edit or refine author-produced content in paper writing, implementation, and experiments.
We take full responsibility for all submitted content.

}
{
    \small
    \bibliographystyle{ieeenat_fullname}
    \bibliography{main}
}


\end{document}